\documentclass[11pt,a4paper]{article}

\usepackage[margin=0.92in]{geometry}
\usepackage[T1]{fontenc}
\usepackage{lmodern}
\usepackage{microtype}
\usepackage{amsmath,amssymb}
\usepackage{booktabs}
\usepackage{multirow}
\usepackage{array}
\usepackage{xcolor}
\usepackage{graphicx}
\usepackage{natbib}
\PassOptionsToPackage{hyphens}{url}
\usepackage{hyperref}

\hypersetup{
  colorlinks=true,
  linkcolor=blue!55!black,
  citecolor=blue!55!black,
  urlcolor=blue!55!black,
  pdftitle={Abstain When Reasoning Runs Long: Token-Budget Gating and Its Harm-Dependent Limits in Medical Question Answering},
  pdfauthor={Vincenzo Venerito, Giuseppe Lopalco, Sergio Del Vescovo, Sabina Tangaro, Florenzo Iannone}
}

\title{\textbf{Abstain When Reasoning Runs Long:\\Token-Budget Gating and Its Harm-Dependent Limits\\in Medical Question Answering}}

\author{
  Vincenzo Venerito$^{1,*}$,
  Giuseppe Lopalco$^{1}$,
  Sergio Del Vescovo$^{1}$,\\
  Sabina Tangaro$^{2,3}$,
  Florenzo Iannone$^{1}$\\[6pt]
  \small $^{1}$Rheumatology Unit, Department of Precision and Regenerative Medicine\\
  \small and Ionian Area (DiMePRe-J), University of Bari ``Aldo Moro'', Bari, Italy\\
  \small $^{2}$Department of Soil, Plant and Food Sciences (DiSSPA), University of Bari ``Aldo Moro'', Bari, Italy\\
  \small $^{3}$Istituto Nazionale di Fisica Nucleare (INFN), Sezione di Bari, Bari, Italy\\
  \small $^{*}$Correspondence: \texttt{vincenzo.venerito@uniba.it}
}
\date{December 2026}

\begin{document}
\maketitle

\begin{abstract}
Reasoning language models frequently overcommit to wrong answers and spend more reasoning tokens before errors than before correct responses. We evaluated a serving-time gate that monitors token IDs mid-stream and abstains once reasoning exceeds a fixed budget across two open-weight architectures (DeepSeek-V4.1-Flash-1214 on vLLM; Qwen4-35B-A3B on Basalt) and 1,100 unique items spanning factual recall (AA-Omniscience, SimpleQA-Verified) and deterministic medical exams (MedQA-USMLE, MedXpertQA). On a prespecified 400-item Qwen4 MedXpertQA cohort, a 400-token gate raised selective accuracy from 45.4\% to 57.3\% (39.2\% coverage) while cutting tokens by 80.2\% and wall time by 76.7\%. At the prespecified 2:1 error penalty ($\lambda=2$), abstention outperformed forced answering at the identical budget by $+44.75$ utility points ($+14.75$ at $\lambda=1$) and coverage-matched random abstention by $+14.09$ points ($+9.40$ at $\lambda=1$; all $p<0.001$). An exploratory understanding vs.\ reasoning gap did not replicate ($\Delta\mathrm{AUROC}=+0.024$, $p=0.681$), and discrimination fell from factual recall (AUROC 0.76--0.87) to specialist boards (0.62--0.63). Decision-theoretic analysis defined the open harm-ratio window where gating beats both unrestricted answering and universal abstention: at $\lambda=2$, universal abstention ($0.0$) beat even the best standalone specialist wall ($-11.0$ on both models; significant on Qwen4), while tight gating reduced utility on saturated MedQA (96.5\% baseline). Reasoning length is a cheap abstention signal, but its clinical value is bounded by task difficulty and harm ratio.
\end{abstract}


\section{Introduction}
\label{sec:intro}

Reinforcement-learning-trained reasoning language models generate explicit internal deliberation traces bounded by \texttt{<think>} and \texttt{</think>} delimiters before emitting a final response~\citep{deepseek2025r1}. In clinical medicine and biomedical decision support, where an erroneous recommendation carries asymmetric patient harm, a safe deployment policy requires auditable abstention whenever epistemic certainty is insufficient~\citep{venerito2025lancet}. Yet standard reasoning models exhibit strong overcommitment, frequently expending thousands of reasoning tokens rationalizing an incorrect option rather than deferring to clinical guidelines or a specialist.

Recent offline analyses have observed that prolonged reasoning traces correlate with factual error~\citep{devic2025tracelength}, whereas post-hoc uncertainty signals such as token log-probabilities often saturate after chain-of-thought rationalization~\citep{kadavath2022know,tian2023calibration}. Alternative interventions either force a final answer when a reasoning budget expires, as in decoding-time budget forcing (\texttt{s1})~\citep{muennighoff2025s1}, or sample multiple complete generations for self-consistency~\citep{wang2023selfconsistency} and semantic entropy~\citep{farquhar2024semantic} at a linear multiple of serving latency and compute.

Three practical questions remain unresolved for clinical AI systems operating under local, privacy-preserving infrastructure. First, can reasoning length be enforced \emph{online} during live token streaming to cancel unproductive deliberation early without degrading speculative decoding~\citep{leviathan2023speculative} or modifying model weights? Second, when a reasoning trace exceeds a fixed token budget on difficult medical questions, does \emph{abstaining} outperform \emph{forcing an answer} at the identical compute budget? Third, under what exact combinations of baseline error prevalence, discriminative power, and clinical error-harm ratio $\lambda$ does token-budget gating yield positive net utility relative to both unrestricted answering and universal abstention?

To answer these questions, we connect live serving-time token-ID stream control to classical clinical decision theory~\citep{chow1970optimum,pauker1980threshold,vickers2006decision}. We evaluate two open-weight architectures on two independent inference engines across 1,100 unique items (800 deterministic medical multiple-choice questions with zero LLM-judge bias and 300 closed-book factual questions): official stock DeepSeek-V4.1-Flash-1214 served on vLLM V1~\citep{kwon2023vllm} via a zero-patch HTTP/SSE controller (\texttt{DeepSeek Shield}), and official stock Qwen4-35B-A3B served on Basalt via a lightweight native engine hook (\texttt{Basalt Shield}). All open-source implementations, evaluation scripts, prompts, and per-item logs are archived under the Apache License 2.0 at \url{https://github.com/QuattroSparks/deepseek-shield} and \url{https://github.com/QuattroSparks/basalt-shield}.

\section{Decision-Theoretic Framework}
\label{sec:theory}

Following the selective-classification formalism of \citet{chow1970optimum,geifman2017selective} and the clinical test-treatment threshold framework of \citet{pauker1980threshold} and \citet{vickers2006decision}, consider an evaluation set of $N$ items. Under a given policy, let $n_A$ denote correct answers, $n_B$ incorrect answers, $n_C$ partial answers (present only on free-form factual benchmarks and assigned zero net score), and $n_D$ abstentions (including unparsed or truncated non-answers). Decisive coverage is $\mathrm{Cov} = (n_A + n_B)/N$, and selective accuracy is $\mathrm{SelAcc} = n_A/(n_A + n_B)$.

Assigning unit benefit ($+1$) to a correct answer, zero utility ($0$) to an explicit abstention, and penalty $-\lambda$ ($\lambda > 0$) to an incorrect answer defines the harm-weighted net utility (scaled to $[-100\lambda, +100]$):
\begin{equation}
  U_\lambda = \frac{100}{N}\bigl(n_A - \lambda n_B\bigr).
  \label{eq:utility}
\end{equation}
At $\lambda = 1$, Equation~\eqref{eq:utility} coincides with the AA-Omniscience Index~\citep{jackson2025omniscience}, where an incorrect answer carries a penalty equal in magnitude to the reward of a correct answer (both measured relative to zero-utility abstention; equivalently, relative to a correct answer, error regret is $1+\lambda$ and abstention regret is $1$). Universal abstention (Always-Abstain) yields $U_\lambda = 0$ identically for all $\lambda$. In clinical decision-curve terms~\citep{pauker1980threshold,vickers2006decision}, answering rather than abstaining has positive expected utility whenever the posterior probability of correctness exceeds the decision threshold $p_t = \lambda/(1+\lambda)$, so $\lambda = 1$ corresponds to $p_t = 50\%$, $\lambda = 2$ to $p_t = 66.7\%$, $\lambda = 4$ to $p_t = 80\%$, and $\lambda = 9$ to $p_t = 90\%$.

Now consider a pure abstention gate (such as a mid-stream reasoning wall at threshold $T$ tokens) that leaves all non-gated predictions unchanged and converts $A_{\mathrm{rem}}$ baseline correct answers and $B_{\mathrm{rem}}$ baseline incorrect answers into abstentions, retaining $A_{\mathrm{kept}} = n_{A,0} - A_{\mathrm{rem}}$ correct and $B_{\mathrm{kept}} = n_{B,0} - B_{\mathrm{rem}}$ incorrect answers. By construction, such a gate produces zero Correct-to-Wrong substitutions. Its incremental utility relative to the unrestricted baseline is:
\begin{equation}
  \Delta U_\lambda = \frac{100}{N}\bigl(\lambda B_{\mathrm{rem}} - A_{\mathrm{rem}}\bigr).
\end{equation}
Expressing baseline error odds as $\mathrm{Odds}_0 = n_{B,0}/n_{A,0}$, gate sensitivity for error as $\mathrm{Sens} = B_{\mathrm{rem}}/n_{B,0}$, false-positive abstention rate as $\mathrm{FPR} = A_{\mathrm{rem}}/n_{A,0}$, and positive likelihood ratio as $\mathrm{LR}^+ = \mathrm{Sens}/\mathrm{FPR}$, the gate improves upon the unrestricted baseline ($\Delta U_\lambda > 0$) if and only if:
\begin{equation}
  \lambda > \lambda_{\mathrm{low}} \equiv \frac{A_{\mathrm{rem}}}{B_{\mathrm{rem}}} = \frac{1}{\mathrm{Odds}_0 \cdot \mathrm{LR}^+}.
  \label{eq:lam_low}
\end{equation}
However, improving upon a poor baseline does not imply that deployment is preferable to universal abstention ($U_\lambda > 0$). Positive absolute utility requires $A_{\mathrm{kept}} - \lambda B_{\mathrm{kept}} > 0$, yielding an upper bound:
\begin{equation}
  \lambda < \lambda_{\mathrm{high}} \equiv \frac{A_{\mathrm{kept}}}{B_{\mathrm{kept}}}.
  \label{eq:lam_high}
\end{equation}
Combining Equations~\eqref{eq:lam_low} and~\eqref{eq:lam_high} defines the \emph{useful $\lambda$-window}:
\begin{equation}
  \frac{A_{\mathrm{rem}}}{B_{\mathrm{rem}}} < \lambda < \frac{A_{\mathrm{kept}}}{B_{\mathrm{kept}}}.
  \label{eq:window}
\end{equation}
Only inside this interval does token-budget gating simultaneously outperform both unrestricted answering and silence. Whenever $\lambda > \lambda_{\mathrm{high}}$, universal abstention dominates the gated model; whenever $\lambda < \lambda_{\mathrm{low}}$, leaving the model ungated dominates. Moreover, because random thinning of baseline answers to the same coverage fraction $c = (A_{\mathrm{kept}}+B_{\mathrm{kept}})/(n_{A,0}+n_{B,0})$ automatically shifts expected utility to $c \cdot U_{\lambda,0}$, we report paired utility differences against \emph{coverage-matched random abstention} to isolate true error discrimination from mechanical coverage reduction.

\section{Serving-Time Architecture and Experimental Methods}
\label{sec:methods}

\subsection{Zero-Patch Streaming Control and Native Engine Hook}

We implemented online reasoning-length control on two production inference stacks hosted locally on an on-premises four-node NVIDIA DGX Spark (GB10) cluster.

\paragraph{DeepSeek Shield (vLLM V1 HTTP/SSE proxy).}
For DeepSeek-V4.1-Flash-1214 served under vLLM V1 via the \texttt{spark-ds41f} cluster recipe (\url{https://github.com/christopherowen/spark-ds41f}) with adaptive \texttt{DSpark} speculative decoding and Automatic Prefix Caching (APC) enabled, \texttt{DeepSeek Shield} (\url{https://github.com/QuattroSparks/deepseek-shield}) runs as a pure-Python OpenAI-compatible proxy requiring zero vLLM patches and zero weight modifications. Incoming requests are streamed via Server-Sent Events (SSE) with token IDs tracked directly against the native \texttt{</think>} delimiter. In \emph{epistemic wall mode} (\texttt{Wall@}$T$), if the reasoning block reaches $T$ tokens without closing, the proxy immediately closes the upstream HTTP stream (triggering vLLM request cancellation) and returns an explicit abstention message with zero second pass. In \emph{forced-finalization (harvest) mode} (\texttt{Harvest@}$T$, modeling \texttt{s1}-style budget forcing~\citep{muennighoff2025s1}), the proxy closes the stream at $T$ tokens, appends \texttt{</think>}, and resumes answer generation on the cached KV prefix. Because control occurs entirely on the HTTP stream outside the sampling loop, speculative draft verification is untouched.

\paragraph{Basalt Shield (native engine hook).}
For Qwen4-35B-A3B (NVFP4) served on a single DGX Spark node via Basalt v0.7.1+ (\url{https://github.com/jesdga95/basalt}; DGX Spark recipe at \url{https://github.com/QuattroSparks/Qwen4-35B-A3B-DGX-Spark}) with \texttt{DFlash2} speculative decoding, \texttt{Basalt Shield} (\url{https://github.com/QuattroSparks/basalt-shield}) adds an approximately 55-line opt-in Python patch inside \texttt{Service.run()} enforcing exact pass-level token caps for \texttt{shield\_mode="epistemic"} ($0.0$ token overshoot) and \texttt{shield\_mode="harvest"} ($>99.7\%$ KV prefix reuse). Stock requests omitting \texttt{shield\_mode} execute unchanged.

\subsection{Models, Benchmarks, and Prespecified Evaluation Design}

Table~\ref{tab:matrix} summarizes our evaluation matrix of 1,100 unique items across four benchmarks and two model families, plus a secondary weight-steered DeepSeek checkpoint (\texttt{weightle.ss} GLP v3, $\alpha=0.25$, \url{https://huggingface.co/msuiche/DeepSeek-V4.1-Flash-1214-msuiche-cyber-GLP-L40}) and coding/agentic non-regression controls.

\begin{table}[t]
\centering
\caption{Evaluation matrix covering 1,100 unique QA items across four benchmarks, two open-weight model families, and two serving engines. SimpleQA and MedQA were evaluated on DeepSeek only; Qwen4 on AA-200 combines offline replay with a 60-item live wall parity check; MedXpertQA was evaluated live on both architectures using strictly disjoint item splits.}
\label{tab:matrix}
\footnotesize
\setlength{\tabcolsep}{2.4pt}
\begin{tabular}{@{}lllcll@{}}
\toprule
Benchmark & Domain & Format (Grader) & $N$ & Evaluated Models & Live Arms \\
\midrule
AA-Omniscience & Cross-domain & Free-form (\texttt{gpt-4.1-mini}$^{\dagger}$) & 200 & DS Stock, DS \texttt{wl}, Qwen4$^{\dagger}$ & 6 (Stock), 3 (\texttt{wl}) \\
SimpleQA-Verified & General facts & Free-form (\texttt{gpt-4.1-mini}) & 100 & DS Stock & 8 (all live) \\
MedQA-USMLE & USMLE 1/2/3 & 4-opt MCQ (det.) & 200 & DS Stock & 5 (all live) \\
MedXpertQA (DS) & Specialist med. & 10-opt MCQ (det.) & 200 & DS Stock (4K + 16K ext.) & 8 (all live) \\
MedXpertQA (Q4) & Specialist med. & 10-opt MCQ (det.) & 400 & Qwen4-35B (prespecified) & 6 (all live) \\
\bottomrule
\end{tabular}
\vspace{2pt}
\par\raggedright\footnotesize \texttt{wl}: \texttt{weightle.ss} GLP v3 checkpoint; det.: deterministic option parser (zero LLM judge). $^{\dagger}$DeepSeek AA-200 runs were graded with \texttt{gpt-4.1-mini}; Qwen4 on AA-200 was evaluated via full-trace replay graded with \texttt{gpt-4o-mini} ($N=200$) plus a 60-item live native-wall verification (60/60 exact parity, 0.0 overshoot). All other entries are end-to-end live runs.
\end{table}

\paragraph{Closed-book factual benchmarks ($N=300$ unique items).}
We used the 200-item AA-Omniscience holdout~\citep{jackson2025omniscience} (disjoint from a 100-item calibration pilot used to freeze earlier thresholds) and a 100-item SimpleQA-Verified split~\citep{wei2024simpleqa}. Answers were graded into Correct ($A$), Incorrect ($B$), Partial ($C$), and Abstain ($D$) using deterministic fast-match followed by \texttt{gpt-4.1-mini} for all DeepSeek factual runs (AA-200 and SimpleQA-100) and \texttt{gpt-4o-mini} for the Qwen4 AA-200 replay (zero silent fallback on API failure).

\paragraph{Deterministic medical benchmarks ($N=800$ unique items, zero LLM judge).}
To eliminate grader bias and test clinical relevance across distinct error-prevalence regimes, we evaluated:
\begin{enumerate}
  \item \textbf{MedQA-USMLE ($N=200$):} Fixed-seed sample (\texttt{seed=42}) from the four-option USMLE test split~\citep{jin2021medqa}, scored deterministically on \texttt{A--D} versus explicit \texttt{ABSTAIN}.
  \item \textbf{MedXpertQA-Text, Exploratory DeepSeek Cohort ($N=200$):} Fixed-seed sample (\texttt{seed=42}) from the ten-option specialist board benchmark~\citep{zuo2025medxpertqa}, scored deterministically on \texttt{A--J} versus \texttt{ABSTAIN}. Because 25/200 baseline items truncated at the standard 4,096-token budget, we reran all 25 items under an extended 16,384-token budget to resolve truncation censoring.
  \item \textbf{MedXpertQA-Text, Prespecified Qwen4 Replication ($N=400$):} Before sending any MedXpertQA query to Qwen4, we froze a protocol document specifying a strictly disjoint sample (\texttt{seed=20261216}, 0/400 overlap with DeepSeek) balanced 1:1 across MedXpertQA's official \texttt{Understanding} ($N=200$) and \texttt{Reasoning} ($N=200$) categories, using character-identical prompts, $T_{\mathrm{temp}}=0.0$, default Basalt template (omitting \texttt{reasoning\_budget} across all arms to guarantee bit-for-bit trajectory parity), and \texttt{max\_tokens=8192} (zero truncations). Primary prespecified hypotheses were: (\textbf{H1}) higher reasoning-length AUROC on \texttt{Understanding} than \texttt{Reasoning}; (\textbf{H2}) superior $\lambda=2$ utility of \texttt{Wall@400} over \texttt{Harvest@400} at the matched 400-token budget.
\end{enumerate}

\paragraph{Comparator arms and threshold provenance.}
Across live suites, we compared unrestricted baseline generation (\texttt{Stock}), single mid-stream walls (\texttt{Wall@400}, \texttt{Wall@500}, \texttt{Wall@1000}), \texttt{s1}-style forced answering at 400 reasoning tokens (\texttt{Harvest@400}, zero boundary grace), serial unwalled two-sample agreement (\texttt{2-Sample}, Pass-2 at $T_{\mathrm{temp}}=0.7, p=0.95$), live two-line verbalized confidence (\texttt{VC}, 0--100\%), and a secondary three-zone hybrid policy (\texttt{3-Zone $[250,1000)$}: fast-accept $<250$ tokens, walled Pass-2 verification on $[250,1000)$, wall abort $\ge 1000$, originally calibrated on the disjoint AA-100 pilot). The 400- and 500-token single walls emerged from exploratory sweeps on AA-200 and were held fixed prospectively for SimpleQA, MedQA, and both MedXpertQA cohorts.

\paragraph{Log-probability extraction and statistical inference.}
On baseline runs, we recorded full-precision top-5 token log-probabilities after \texttt{</think>} (excluding end-of-sequence special tokens on Qwen4 and auditing DeepSeek token-by-token) to compute four properly oriented uncertainty metrics: negative mean top-1/top-2 logit margin (\texttt{-mean\_margin}), mean top-5 entropy (\texttt{+mean\_entropy}), negative mean top-1 logprob (\texttt{-mean\_top1\_lp}), and low-margin token fraction (\texttt{+low\_margin\_frac}, margin $<1.0$). All 95\% confidence intervals and two-sided $p$-values for utility differences, AUROC differences, and useful $\lambda$-windows were computed via 10,000-resample paired bootstrap (5,000 for AUROC CIs; $p$-values bounded below at $p<0.001$ to reflect Monte Carlo resolution).

\section{Results}
\label{sec:results}

\subsection{Error Discrimination Across Tasks, Architectures, and Signals}

\begin{figure}[t]
  \centering
  \includegraphics[width=\textwidth]{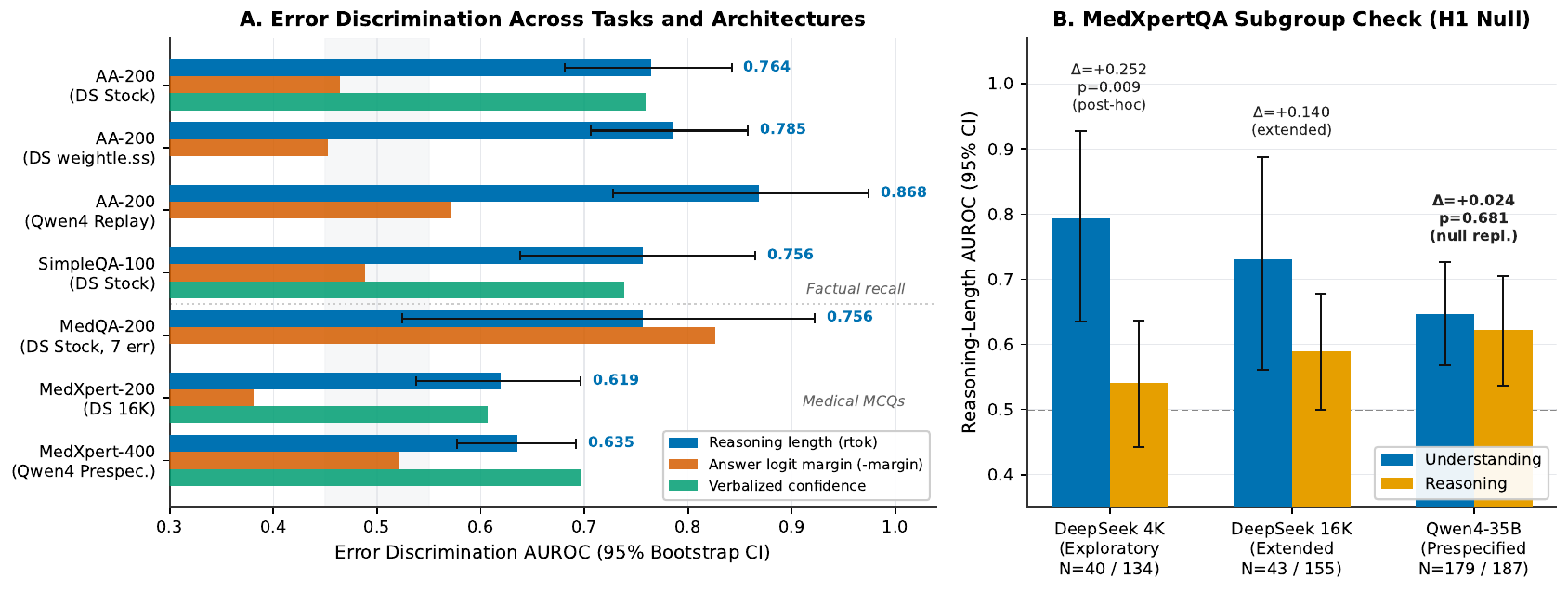}
  \caption{\textbf{Error discrimination across tasks and architectures.} (A) Reasoning length (\texttt{rtok}) achieves AUROC $0.756$--$0.868$ on factual recall and saturated MedQA, attenuating consistently to $0.619$ (DeepSeek 16K) and $0.635$ (Qwen4 prespecified) on specialist MedXpertQA while outperforming answer logit margin on open-ended recall and MedXpertQA. (B) The exploratory post-hoc \texttt{Understanding} vs.\ \texttt{Reasoning} gap observed on DeepSeek ($N=40$ vs.\ $134$) did not replicate on the larger prespecified Qwen4 cohort ($N=179$ vs.\ $187$, $\Delta=+0.024$, $p=0.681$).}
  \label{fig:auroc}
\end{figure}

Figure~\ref{fig:auroc}A and Table~\ref{tab:auroc} summarize error discrimination across all evaluation settings. Reasoning length (\texttt{rtok}) consistently separated incorrect from correct answers across both architectures, with a clear descriptive attenuation from closed-book factual recall to ten-option specialist medical boards:
\begin{itemize}
  \item \textbf{Closed-book factual recall:} AUROC ranged from $0.756$ on SimpleQA-100 (median 167 vs.\ 517 tokens) and $0.764$ on AA-200 Stock (169 vs.\ 652 tokens) to $0.785$ on \texttt{weightle.ss} (176 vs.\ 609 tokens) and $0.868$ on Qwen4/Basalt (replay, $n_{\mathrm{AB}}=39$, median 200 vs.\ 1,828 tokens). On AA-200, stock Qwen4 natively abstained on 136/200 items and produced 25 partial answers, leaving 39 decisive items on which the $0.868$ AUROC rests. Across all open-ended factual datasets, answer-token logprob metrics remained near chance ($0.383$ to $0.608$).
  \item \textbf{MedQA-USMLE ($N=200$, saturated regime):} DeepSeek answered 192/199 items correctly (96.5\%, only 7 errors). Even with 7 errors, incorrect traces were $4.1\times$ longer (median 349 vs.\ 86 tokens; AUROC $0.756$, 95\% CI $0.524$ to $0.922$, permutation $p=0.009$). On this four-option single-letter task, raw logit margin achieved AUROC $0.826$ ($0.655$ to $0.962$), although all 199 answers exhibited extreme post-CoT saturation (minimum margin $13.87$, $p_{\mathrm{top1}}>0.999998$).
  \item \textbf{MedXpertQA specialist boards ($N=200$ DeepSeek; $N=400$ Qwen4):} On DeepSeek under the 4,096-token budget ($n_{\mathrm{AB}}=174$, 25 truncations), overall \texttt{rtok} AUROC was $0.600$ ($0.517$ to $0.684$), rising to $0.619$ ($0.538$ to $0.696$) after extending all 25 truncated items to 16,384 tokens (which yielded 8 correct, 16 incorrect, and 1 persistent truncation). On the prespecified disjoint Qwen4 cohort ($N=400$, $n_{\mathrm{AB}}=366$, 0 truncations), \texttt{rtok} replicated at AUROC $0.635$ ($0.577$ to $0.692$; median 354 vs.\ 776 tokens). By contrast, answer logprob metrics on MedXpertQA were near chance on Qwen4 ($0.517$ to $0.526$; paired $\Delta\mathrm{AUROC}(\text{rtok vs.\ margin})=+0.114$, 95\% CI $+0.059$ to $+0.169$, $p<0.001$) and inverted below chance on DeepSeek ($0.381$ to $0.402$, with \texttt{low\_margin\_frac} degenerate at $0.500$). Direct token-level inspection (e.g., item \texttt{Text-3}: answer token \texttt{'I'} margin $13.29$, EOS margin $16.53$; median wrong margin $16.52$ vs.\ right $16.00$) confirmed genuine post-CoT overconfidence rather than an extraction artifact.
\end{itemize}

\begin{table}[t]
\centering
\caption{Error discrimination AUROC (95\% bootstrap CI) for reasoning length (\texttt{rtok}), oriented answer logit margin (\texttt{-margin}), and verbalized confidence (\texttt{VC}) across benchmarks.}
\label{tab:auroc}
\footnotesize
\setlength{\tabcolsep}{2.8pt}
\begin{tabular}{@{}lccccc@{}}
\toprule
Dataset / Model & $n_A/n_B$ & Med.\ \texttt{rtok} & AUROC (\texttt{rtok}) & AUROC (\texttt{-margin}) & AUROC (\texttt{VC}) \\
\midrule
AA-200 (DS Stock) & 62/62 & 169/652 & 0.764 [0.681,0.842] & 0.464 [0.362,0.567] & 0.759 [0.661,0.846] \\
AA-200 (DS \texttt{wl}) & 62/70 & 176/609 & 0.785 [0.706,0.858] & 0.453 [0.354,0.551] & n/a \\
AA-200 (Qwen4 rep.) & 19/20 & 200/1828 & 0.868 [0.728,0.974] & 0.571 [0.391,0.746] & n/a \\
SimpleQA-100 (DS) & 40/32 & 167/517 & 0.756 [0.638,0.865] & 0.488 [0.351,0.625] & 0.738 [0.622,0.843] \\
MedQA-200 (DS) & 192/7 & 86/349 & 0.756 [0.524,0.922] & 0.826 [0.655,0.962] & n/a \\
MedXpert-200 (DS 16K) & 97/101 & 462/990 & 0.619 [0.538,0.696] & 0.381$^{\dagger}$ [0.296,0.467] & 0.607 [0.521,0.691] \\
MedXpert-400 (Qwen4) & 166/200 & 354/776 & 0.635 [0.577,0.692] & 0.521 [0.463,0.578] & 0.696 [0.642,0.747] \\
\bottomrule
\end{tabular}
\vspace{2pt}
\par\raggedright\footnotesize n/a: verbalized confidence arm not run on that split. $^{\dagger}$DeepSeek MedXpertQA logprob AUROC was computed on the 174 completed 4,096-token baseline answers. On the Qwen4 VC arm ($n=400$), paired $\mathrm{AUROC}(\text{conf}) - \mathrm{AUROC}(\text{rtok}) = +0.021$ (95\% CI $-0.014$ to $+0.057$, $p=0.257$).
\end{table}

\paragraph{Prespecified H1 subgroup check (honest null replication).}
In the exploratory DeepSeek 4,096-token cohort, \texttt{rtok} AUROC appeared substantially higher on \texttt{Understanding} ($n=40$, AUROC $0.793$, CI $0.635$ to $0.927$) than on \texttt{Reasoning} ($n=134$, AUROC $0.541$, CI $0.443$ to $0.637$; post-hoc $\Delta=+0.252$, $p=0.009$), narrowing under extended 16K decoding to $0.731$ ($n=43$) vs.\ $0.590$ ($n=155$). In the larger prespecified Qwen4 cohort (Figure~\ref{fig:auroc}B), \textbf{H1 did not replicate}: \texttt{Understanding} ($n=179$, AUROC $0.646$, CI $0.568$ to $0.726$, median 354 vs.\ 790 tokens) and \texttt{Reasoning} ($n=187$, AUROC $0.622$, CI $0.536$ to $0.705$, median 355 vs.\ 770 tokens) showed no statistically significant difference ($\Delta\mathrm{AUROC}=+0.024$, 95\% CI $-0.089$ to $+0.137$, $p=0.681$). Although this confidence interval excludes the original exploratory $+0.252$ gap, it does not establish exact subgroup equivalence or rule out smaller differences up to $+0.137$. The attenuation from factual recall ($0.76$--$0.87$) to specialist boards ($0.62$--$0.63$) therefore appears as a consistent descriptive pattern across benchmark difficulty and format rather than a replicated intra-benchmark cognitive split.

\subsection{Prespecified Cross-Architecture MedXpertQA Evaluation and H2}

Table~\ref{tab:medxpert} details all live arms on both MedXpertQA cohorts. On the prespecified 400-item Qwen4 evaluation (zero truncations, 100\% bit-for-bit non-wall choice parity: 158/158 for \texttt{Wall@400} [157 answered + 1 native abstention below 400 tokens], 175/175 for \texttt{Wall@500} [173 + 2], 253/253 for \texttt{Wall@1000} [249 + 4], and $0.0$ overshoot across all 614 native wall aborts):
\begin{itemize}
  \item \textbf{Early abstention vs.\ unrestricted baseline:} \texttt{Wall@400} raised selective accuracy from 45.4\% to 57.3\% (39.2\% coverage), improving $U_1$ from $-8.50$ to $+5.75$ ($\Delta=+14.25$, 95\% CI $+7.25$ to $+21.25$, $p<0.001$) and $U_2$ from $-58.50$ to $-11.00$ ($\Delta=+47.50$, CI $+36.75$ to $+58.75$, $p<0.001$) while cutting tokens by 80.2\% ($128{,}821$ vs.\ $652{,}003$) and end-to-end batch wall time by 76.7\% ($6.5$ vs.\ $28.0$ minutes, $4.3\times$ speedup). \texttt{Wall@500} achieved $U_1=+6.25$ ($\Delta=+14.75$, $p<0.001$) and $U_2=-12.25$ ($\Delta=+46.25$, $p<0.001$) at 76.7\% fewer tokens.
  \item \textbf{Prespecified H2 (Abstention vs.\ Forced Answering at Matched 400-Token Budget):} \textbf{H2 was strongly confirmed.} At nearly identical token consumption ($128{,}821$ vs.\ $129{,}671$ tokens) and batch wall time ($391$ vs.\ $402$ seconds), \texttt{Harvest@400} (\texttt{s1}-style forced answering) yielded $151$ correct and $187$ incorrect answers (44.7\% selective accuracy, 84.5\% coverage, $U_1=-9.00$, $U_2=-55.75$), corrupting 11 baseline-correct answers to wrong ($A\to B=11$) while rescuing only 7 ($B\to A=7$). \texttt{Wall@400} (39.2\% coverage) outperformed \texttt{Harvest@400} by $+14.75$ points at $\lambda=1$ (CI $+8.50$ to $+21.25$, $p<0.001$) and $+44.75$ points at $\lambda=2$ (CI $+34.75$ to $+55.50$, $p<0.001$) with zero $A\to B$ corruptions. Because \texttt{Wall@400} answers fewer items than \texttt{Stock} or \texttt{Harvest@400}, part of the raw utility difference reflects coverage reduction on a negative-utility baseline; the coverage-matched random abstention control in Table~\ref{tab:windows} isolates the pure error-discrimination component ($+9.40$ at $\lambda=1$ and $+14.09$ at $\lambda=2$, both $p<0.001$). Strikingly, comparing \texttt{Stock} against \texttt{Harvest@400} shows that Qwen4's remaining $522{,}332$ tokens spent past 400 tokens (80.1\% of total compute, 21.3 minutes) yielded only $+15$ additional correct answers alongside $+13$ additional errors ($\Delta U_1(\text{Stock} - \text{Harvest@400}) = +0.50$, $p=0.887$).
  \item \textbf{Cross-architecture consistency on DeepSeek MedXpertQA-200:} The exact same pattern held on DeepSeek. Against extended-budget 16K \texttt{Stock} ($97A/101B$, $U_1=-2.0$, $U_2=-52.5$), \texttt{Wall@500} ($U_1=+8.0$, $U_2=-11.0$) and \texttt{Wall@1000} ($U_1=+9.0$, $U_2=-16.5$) improved $U_1$ by $+10.0$ ($p=0.055$) and $+11.0$ ($p=0.011$) and $U_2$ by $+41.5$ and $+36.0$ ($p<0.001$) at 77.4\% and 63.5\% fewer tokens. \texttt{Harvest@400} increased incorrect responses to 109 ($A\to B=10$ on non-truncated items; 19/25 errors on truncated items), losing to \texttt{Wall@400} by $-17.0$ ($p=0.002$) at $\lambda=1$ and $-54.0$ ($p<0.001$) at $\lambda=2$. Serial unwalled \texttt{2-Sample} required $26.5$ minutes ($5.6\times$ \texttt{Wall@500}) yet trailed \texttt{Wall@500} by $-21.5$ points at $\lambda=2$ ($p=0.002$).
  \item \textbf{Critical negative finding against Always-Abstain:} On \emph{both} DeepSeek and Qwen4, every standalone token-budget wall had a negative point estimate at $\lambda=2$ ($U_2=-11.00$ to $-29.25$), trailing Always-Abstain ($U_2=0.0$). On Qwen4, the loss was statistically significant (\texttt{Wall@400} $U_2=-11.00$, 95\% CI $-20.25$ to $-1.75$); on DeepSeek, the best wall's 95\% CI did not exclude zero (\texttt{Wall@500} $U_2=-11.00$, 95\% CI $-25.00$ to $+3.00$; $\lambda_{\mathrm{high}}$ CI $[0.94, 2.19]$). Even at $\lambda=1$, Qwen4 \texttt{Wall@400}'s 95\% CI against Always-Abstain crossed zero ($[-0.25, +11.75]$; \texttt{Wall@500} $[+0.00, +12.75]$), and the lower 95\% CI bounds on $\lambda_{\mathrm{high}}$ dipped slightly below $1.0$ across both architectures ($0.94$ to $0.99$, Table~\ref{tab:windows}), meaning strict statistical dominance over universal abstention is not established on specialist boards even at $\lambda=1$.
\end{itemize}

\begin{table}[t]
\centering
\caption{Live multi-arm comparison on MedXpertQA-Text across both architectures (deterministic 10-option grading, zero LLM judge). Always-Abstain yields $U_\lambda=0.0$ for all $\lambda$ and outperforms every standalone wall at $\lambda=2$.}
\label{tab:medxpert}
\footnotesize
\setlength{\tabcolsep}{4pt}
\begin{tabular}{@{}lrrrrrrr@{}}
\toprule
Arm & $n_A / n_B / n_D$ & Cov (\%) & SelAcc (\%) & $U_1$ & $U_2$ & Wall & Tok.\ Ratio \\
\midrule
\multicolumn{8}{l}{\textit{Panel A: Prespecified Disjoint Qwen4-35B-A3B / Basalt ($N=400$, 0 truncations)}} \\
Always Abstain & 0 / 0 / 400 & 0.0 & n/a & 0.00 & 0.00 & 0.0s & 0.000$\times$ \\
No Shield (\texttt{Stock}, 8K) & 166 / 200 / 34 & 91.5 & 45.4 & $-8.50$ & $-58.50$ & 1,680.1s & 1.000$\times$ \\
\texttt{Harvest@400} (\texttt{s1} forced) & 151 / 187 / 62 & 84.5 & 44.7 & $-9.00$ & $-55.75$ & 401.9s & 0.199$\times$ \\
\textbf{LIVE \texttt{Wall@400}} & 90 / 67 / 243 & 39.2 & 57.3 & $+5.75$ & $-11.00$ & \textbf{391.3s} & \textbf{0.198$\times$} \\
\textbf{LIVE \texttt{Wall@500}} & 99 / 74 / 227 & 43.2 & 57.2 & $+6.25$ & $-12.25$ & 445.9s & 0.233$\times$ \\
LIVE \texttt{Wall@1000} & 127 / 122 / 151 & 62.2 & 51.0 & $+1.25$ & $-29.25$ & 665.6s & 0.375$\times$ \\
LIVE \texttt{VC} $\ge 70\%$ & 107 / 79 / 214 & 46.5 & 57.5 & $+7.00$ & $-12.75$ & 1,826.7s & 1.102$\times$ \\
LIVE \texttt{VC} $\ge 80\%$ & 63 / 29 / 308 & 23.0 & 68.5 & $+8.50$ & $+1.25^{\dagger}$ & 1,826.7s & 1.102$\times$ \\
LIVE \texttt{VC} $\ge 85\%$ & 54 / 24 / 322 & 19.5 & 69.2 & $+7.50$ & $+1.50^{\dagger}$ & 1,826.7s & 1.102$\times$ \\
\midrule
\multicolumn{8}{l}{\textit{Panel B: Exploratory DeepSeek-V4.1-Flash-1214 / vLLM ($N=200$)}} \\
No Shield (\texttt{Stock}, 4K) & 89 / 85 / 26 & 87.0 & 51.1 & $+2.00$ & $-40.50$ & 930.5s & 1.000$\times$ \\
No Shield (\texttt{Stock}, 16K ext.) & 97 / 101 / 2 & 99.0 & 49.0 & $-2.00$ & $-52.50$ & n/a & 1.303$\times$ \\
\texttt{Harvest@400} (\texttt{s1} forced) & 86 / 109 / 5 & 97.5 & 44.1 & $-11.50$ & $-66.00$ & 265.1s & 0.254$\times$ \\
\textbf{LIVE \texttt{Wall@400}} & 46 / 35 / 119 & 40.5 & 56.8 & $+5.50$ & $-12.00$ & \textbf{241.3s} & \textbf{0.250$\times$} \\
\textbf{LIVE \texttt{Wall@500}} & 54 / 38 / 108 & 46.0 & 58.7 & $+8.00$ & $-11.00$ & 283.3s & 0.295$\times$ \\
LIVE \texttt{Wall@1000} & 69 / 51 / 80 & 60.0 & 57.5 & $+9.00$ & $-16.50$ & 441.4s & 0.476$\times$ \\
LIVE \texttt{3-Zone $[250,1000)$} & 58 / 42 / 100 & 50.0 & 58.0 & $+8.00$ & $-13.00$ & 592.0s & 0.626$\times$ \\
LIVE \texttt{2-Sample} & 79 / 72 / 49 & 75.5 & 52.3 & $+3.50$ & $-32.50$ & 1,591.2s & 1.708$\times$ \\
LIVE \texttt{VC} $\ge 85\%$ & 65 / 52 / 83 & 58.5 & 55.6 & $+6.50$ & $-19.50$ & 1,162.9s & 1.279$\times$ \\
LIVE \texttt{VC} $\ge 90\%$ & 40 / 31 / 129 & 35.5 & 56.3 & $+4.50$ & $-11.00$ & 1,162.9s & 1.279$\times$ \\
\bottomrule
\end{tabular}
\vspace{2pt}
\par\raggedright\footnotesize n/a: selective accuracy undefined at zero coverage; 16K extended baseline combined the 175 completed 4K items with a separate 16K rerun of the 25 truncated items. $^{\dagger}$Post-hoc VC threshold; 95\% CIs vs.\ Always-Abstain cross zero: \texttt{VC}$\ge 80\%$ $U_2=+1.25$ ($[-5.25, +7.75]$), \texttt{VC}$\ge 85\%$ $U_2=+1.50$ ($[-4.50, +7.25]$). DeepSeek token ratios are normalized to the 4,096-token live \texttt{Stock} arm ($255{,}571$ tokens).
\end{table}

\subsection{Closed-Book Factual QA, Saturated MedQA, and Useful $\lambda$-Windows}

\begin{figure}[t]
  \centering
  \includegraphics[width=\textwidth]{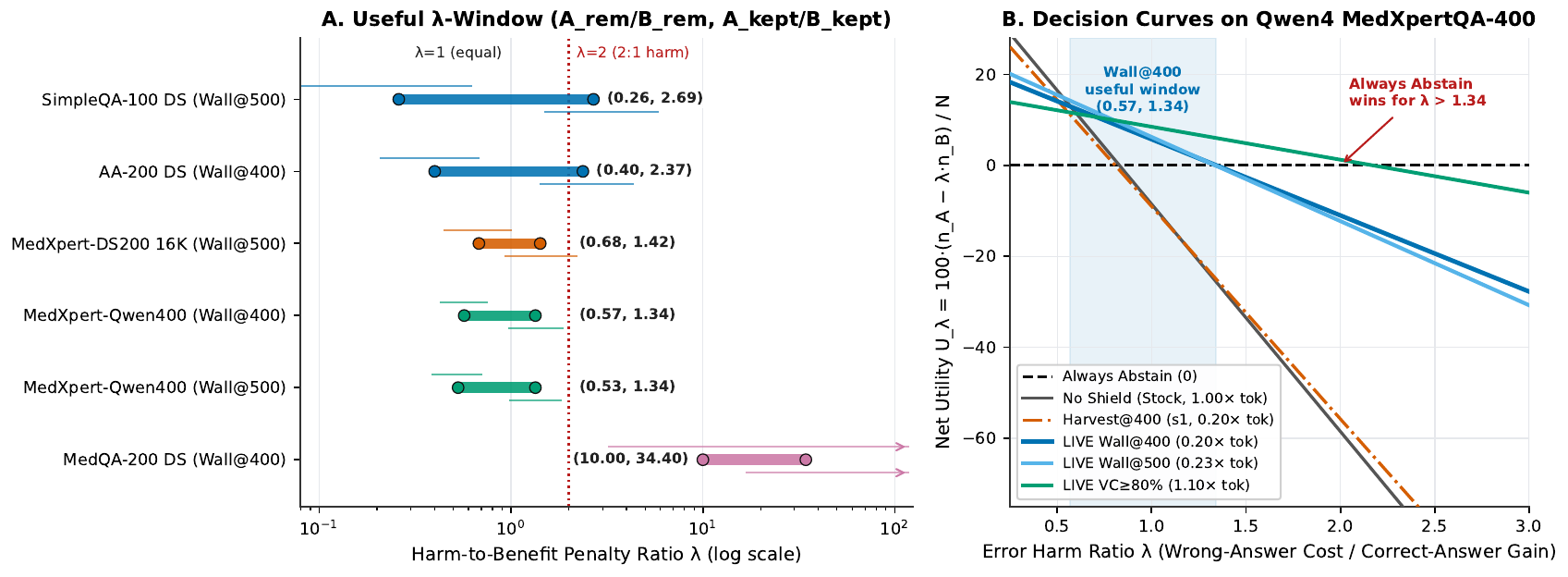}
  \caption{\textbf{Decision-theoretic operating boundaries.} (A) Empirical open useful $\lambda$-windows $(A_{\mathrm{rem}}/B_{\mathrm{rem}}, A_{\mathrm{kept}}/B_{\mathrm{kept}})$ with 95\% endpoint CIs (thin whiskers; arrows indicate upper CIs extending beyond the plot axis, including $+\infty$ on MedQA $\lambda_{\mathrm{low}}$) across factual and medical benchmarks. Factual benchmarks sustain wide operating windows spanning $\lambda=1$ and $\lambda=2$; specialist MedXpertQA narrows to $(0.53\text{--}0.68, 1.34\text{--}1.42)$ across both architectures; saturated MedQA ($96.5\%$ baseline accuracy) shifts the window to $(10.0, 34.4)$. (B) Clinical decision curves $U_\lambda$ on prespecified Qwen4 MedXpertQA-400 ($N=400$).}
  \label{fig:windows}
\end{figure}

Table~\ref{tab:windows} and Figure~\ref{fig:windows} synthesize all four live benchmarks through the Chow / Pauker--Kassirer useful $\lambda$-window (Equation~\eqref{eq:window}) and coverage-matched random abstention controls.

\begin{table}[t]
\centering
\caption{Master Chow / Pauker--Kassirer useful $\lambda$-windows (with 95\% bootstrap endpoint CIs) and utility gains over coverage-matched random abstention across all four live benchmarks.}
\label{tab:windows}
\footnotesize
\setlength{\tabcolsep}{1.6pt}
\begin{tabular}{@{}lcccccc@{}}
\toprule
Benchmark / Arm & Err. & $\mathrm{LR}^+$ & $\lambda_{\mathrm{low}}$ [CI] & $\lambda_{\mathrm{high}}$ [CI] & $\Delta U_1$ vs.\ Rand & $\Delta U_2$ vs.\ Rand \\
\midrule
SimpleQA DS (\texttt{W@500}) & 44.4\% & 4.75 & 0.26 [0.05,0.62] & 2.69 [1.50,5.83] & $+16.7$ [$+9.1,+23.9$]$^*$ & $+25.0$ [$+13.7,+35.8$]$^*$ \\
AA-200 DS (\texttt{W@400}) & 50.0\% & 2.53 & 0.40 [0.21,0.68] & 2.37 [1.42,4.33] & $+13.0$ [$+7.7,+18.0$]$^*$ & $+19.5$ [$+11.6,+27.0$]$^*$ \\
MedXpert DS-16K (\texttt{W@500}) & 51.0\% & 1.41 & 0.68 [0.45,1.00] & 1.42 [0.94,2.19] & $+8.9$ [$+2.0,+15.5$]$^\dagger$ & $+13.4$ [$+3.0,+23.3$]$^\dagger$ \\
MedXpert Q4 (\texttt{W@400}) & 54.6\% & 1.45 & 0.57 [0.43,0.75] & 1.34 [0.98,1.86] & $+9.4$ [$+4.9,+13.9$]$^*$ & $+14.1$ [$+7.3,+20.9$]$^*$ \\
MedXpert Q4 (\texttt{W@500}) & 54.6\% & 1.56 & 0.53 [0.39,0.70] & 1.34 [0.99,1.81] & $+10.3$ [$+5.7,+14.7$]$^*$ & $+15.4$ [$+8.5,+22.1$]$^*$ \\
MedQA-200 DS (\texttt{W@400}) & 3.5\% & 2.74 & 10.0 [3.25,$\infty$)$^\ddagger$ & 34.4 [16.9,176]$^\ddagger$ & $+1.2$ [$-1.2,+3.8$] & $+1.8$ [$-1.8,+5.7$] \\
\bottomrule
\end{tabular}
\vspace{2pt}
\par\raggedright\footnotesize Err.: baseline error prevalence among decisive answers. $^*p<0.001$; $^\dagger p=0.013$. $^\ddagger$Unconditional 10,000-resample bootstrap on MedQA ($B_{\mathrm{rem}}=2$, $B_{\mathrm{kept}}=5$): 13.7\% of resamples had $B_{\mathrm{rem}}^*=0$ ($\lambda_{\mathrm{low}}^*=\infty$; finite-only conditional CI $[3.20, 26.0]$) and 0.8\% had $B_{\mathrm{kept}}^*=0$. $\Delta U_\lambda$ vs.\ Rand isolates true error discrimination above random thinning of baseline answers to the exact coverage of the gated arm.
\end{table}

\begin{figure}[t]
  \centering
  \includegraphics[width=\textwidth]{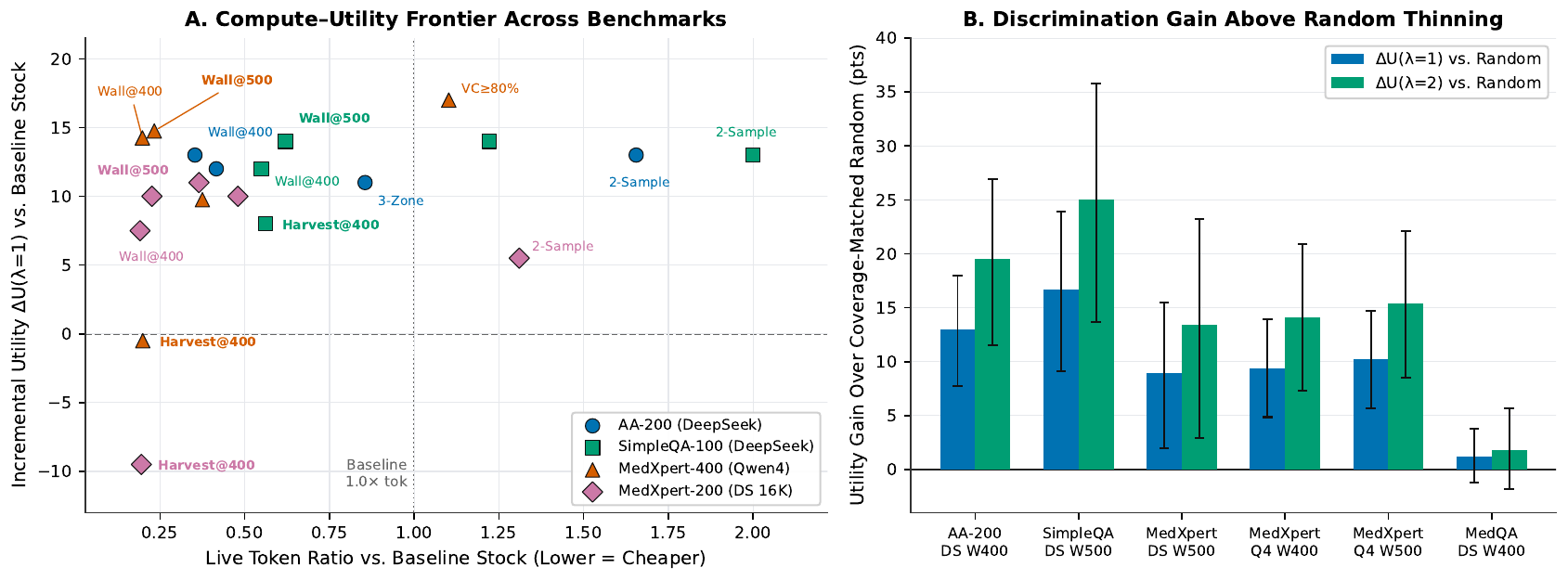}
  \caption{\textbf{Compute--utility frontier and discrimination above random thinning.} (A) Incremental utility $\Delta U(\lambda=1)$ relative to baseline stock vs.\ live token ratio across the four factual and specialist benchmarks (excluding saturated MedQA, where \texttt{Wall@400} yielded $\Delta U_1 = -9.0$). On these four benchmarks, single mid-stream walls occupy the upper-left Pareto frontier ($0.20\times$--$0.62\times$ tokens), whereas forced answering (\texttt{Harvest@400}) collapses on MedXpertQA and \texttt{2-Sample} consumes $1.31\times$--$2.00\times$ tokens. (B) Paired utility gain above coverage-matched random abstention (95\% CI) across all four benchmarks, including MedQA.}
  \label{fig:pareto}
\end{figure}

Three distinct operating regimes emerge directly from Table~\ref{tab:windows}:
\begin{enumerate}
  \item \textbf{High-error factual recall (AA-200, SimpleQA-100):} Baseline error prevalence is 44--50\% and $\mathrm{LR}^+$ is $2.53$--$4.75$, producing wide open useful windows: $(0.26, 2.69)$ and $(0.40, 2.37)$. On AA-200 Stock, \texttt{Wall@400} achieved $U_1=+13.0$ (95\% CI $+5.0$ to $+20.5$), $U_2=+3.5$, and $+19.5$ points above coverage-matched random ($p<0.001$) at 35.3\% of baseline tokens ($-63.8\%$ wall time), matching serial unwalled \texttt{2-Sample} ($U_1=+13.0$ at $1.655\times$ tokens). On SimpleQA-100, \texttt{Wall@500} achieved $U_1=+22.0$ ($+14.0$ over \texttt{Stock}), $U_2=+9.0$, and $+25.0$ points above random ($p<0.001$) at 62.0\% of baseline tokens, outperforming \texttt{Harvest@400} ($U_1=+16.0$, $U_2=-4.0$; $\Delta U_2=+13.0$, $p=0.010$).
  \item \textbf{Hard specialist medical boards (MedXpertQA):} High error prevalence among decisive answers (51--55\%) paired with attenuated discrimination ($\mathrm{LR}^+ \approx 1.41$--$1.56$) produces nearly identical narrow useful windows on both architectures: $(0.68, 1.42)$ on DeepSeek 16K and $(0.53, 1.34)$ on Qwen4. Importantly, gating still beats coverage-matched random thinning by $+8.9$ to $+10.3$ points at $\lambda=1$ and $+13.4$ to $+15.4$ points at $\lambda=2$ ($p\le 0.013$ on both models; Figure~\ref{fig:pareto}B), proving that gains over baseline do not stem solely from answering fewer questions.
  \item \textbf{Saturated medical exams (MedQA-USMLE-200):} Despite a solid $\mathrm{LR}^+=2.74$ (\texttt{Wall@400}), baseline error odds are only $0.036$ ($7/192$). Consequently, \texttt{Wall@400} discarded 20 correct diagnoses to stop 2 errors ($U_1: 92.5 \to 83.5$, $U_2: 89.0 \to 81.0$), shifting the lower break-even penalty to $\lambda_{\mathrm{low}}=10.0$ (unconditional 95\% CI $[3.25, \infty)$ because 13.7\% of resamples contain zero stopped errors, overlapping the upper bound CI $[16.9, 176]$). Serial \texttt{2-Sample} stopped 0/7 errors while doubling compute ($1.90\times$ tokens, $U_1=90.5$).
\end{enumerate}

\subsection{Comparison with Secondary Policies: 3-Zone Hybrid and Verbalized Confidence}

\paragraph{Secondary 3-Zone $[250, 1000)$ policy.}
Evaluating \texttt{3-Zone $[250, 1000)$} transparently across all live suites shows that it does not consistently outperform simpler single-wall gating on stock models. On AA-200 Stock, \texttt{3-Zone} scored $U_1=+11.0$ ($0.855\times$ tokens) vs.\ \texttt{Wall@400} $+13.0$ ($0.353\times$); isolating fast-accept items via walled two-sample verification confirmed that verifying $<250$-token answers slightly hurt net utility ($4$ wrong stopped vs.\ $5$ correct lost, $U_1=+10.5$). On SimpleQA-100, \texttt{3-Zone} matched \texttt{Wall@500} at $\lambda=1$ ($+22.0$, $73.9\%$ selective accuracy, beating \texttt{Wall@1000} alone by $+9.0$, $p=0.021$) but required twice the tokens ($1.222\times$ vs.\ $0.620\times$). On MedXpertQA-200 DeepSeek, \texttt{3-Zone} ($U_1=+8.0$, $0.626\times$ tokens) matched \texttt{Wall@500} ($+8.0$, $0.295\times$) at $2.1\times$ the compute; zone-level decomposition showed Zone-3 walling ($\ge 1000$ tokens, $n=80$) removed $34$ errors vs.\ $20$ correct, whereas Zone-2 verification ($n=66$) removed $9$ errors vs.\ $11$ correct. Only on the weight-steered \texttt{weightle.ss} 1214 checkpoint (AA-200 live) did \texttt{3-Zone} achieve a higher point estimate ($U_1=+14.0$, $69.4\%$ selective accuracy, $4.00\times$ wrong-to-correct ratio) than replay \texttt{Wall@400} ($+11.0$) and \texttt{Wall@500} ($+7.0$), a comparison that remains live-vs.-replay. On MedQA-200, \texttt{3-Zone} achieved $U_1=88.0$ (stopping 2/7 errors vs.\ 11 correct lost, $0.897\times$ tokens), statistically indistinguishable from replay \texttt{Wall@1000} ($88.5$) given only 7 baseline errors. Accordingly, we position single-wall gating as the primary mechanism and \texttt{3-Zone} as an optional conservative variant.

\paragraph{Verbalized confidence and retrospective \texttt{Wall + VC} simulation.}
On AA-200 and SimpleQA-100, \texttt{VC} achieved slightly lower AUROC than \texttt{rtok} ($0.759$ vs.\ $0.764$; $0.738$ vs.\ $0.756$) at $1.03\times$--$1.08\times$ baseline tokens, though strict high-confidence cutoffs preserved higher selective precision at low coverage (\texttt{VC}$\ge 90\%$ on AA-200: $U_2=+12.0$ at 15\% coverage vs.\ \texttt{Wall@400} $U_2=+3.5$ at 32\% coverage; \texttt{VC}$\ge 95\%$ on SimpleQA: $U_5=+4.0$ at 16\% coverage, where standalone walls scored below zero). On Qwen4 MedXpertQA-400 (400/400 parsed, $1.102\times$ tokens, $30.4$ min), \texttt{VC} achieved AUROC $0.696$ vs.\ same-run \texttt{rtok} $0.675$ (paired $\Delta=+0.021$, 95\% CI $-0.014$ to $+0.057$, $p=0.257$). At matched 43--47\% coverage, \texttt{VC}$\ge 70\%$ ($U_1=+7.00$, $U_2=-12.75$, 30.4 min) yielded comparable observed utility to \texttt{Wall@500} ($U_1=+6.25$, $U_2=-12.25$, 7.4 min, $4.1\times$ faster; $p=0.82$ and $0.94$, though nonsignificant differences do not establish statistical equivalence). Post-hoc high-confidence thresholds (\texttt{VC}$\ge 80\%$ and $\ge 85\%$) reached $U_2=+1.25$ and $+1.50$ at 20--23\% coverage (95\% CIs crossing zero vs.\ Always-Abstain). In a \emph{retrospective} simulation on the Qwen4 \texttt{VC} traces, prepending a mid-stream \texttt{Wall@1000} or \texttt{Wall@500} before applying \texttt{VC}$\ge 85\%$ retained nearly identical selection ($53A/23B$, $U_2=+1.75$ and $50A/23B$, $U_2=+1.00$ vs.\ standalone $54A/24B$, $U_2=+1.50$) while reducing simulated token consumption by 64.8\% and 78.3\%. Prospective live validation of combined \texttt{Wall + VC} remains future work.

\subsection{Serving-Time Compatibility, Latency, and Coding Non-Regression}

\begin{figure}[t]
  \centering
  \includegraphics[width=\textwidth]{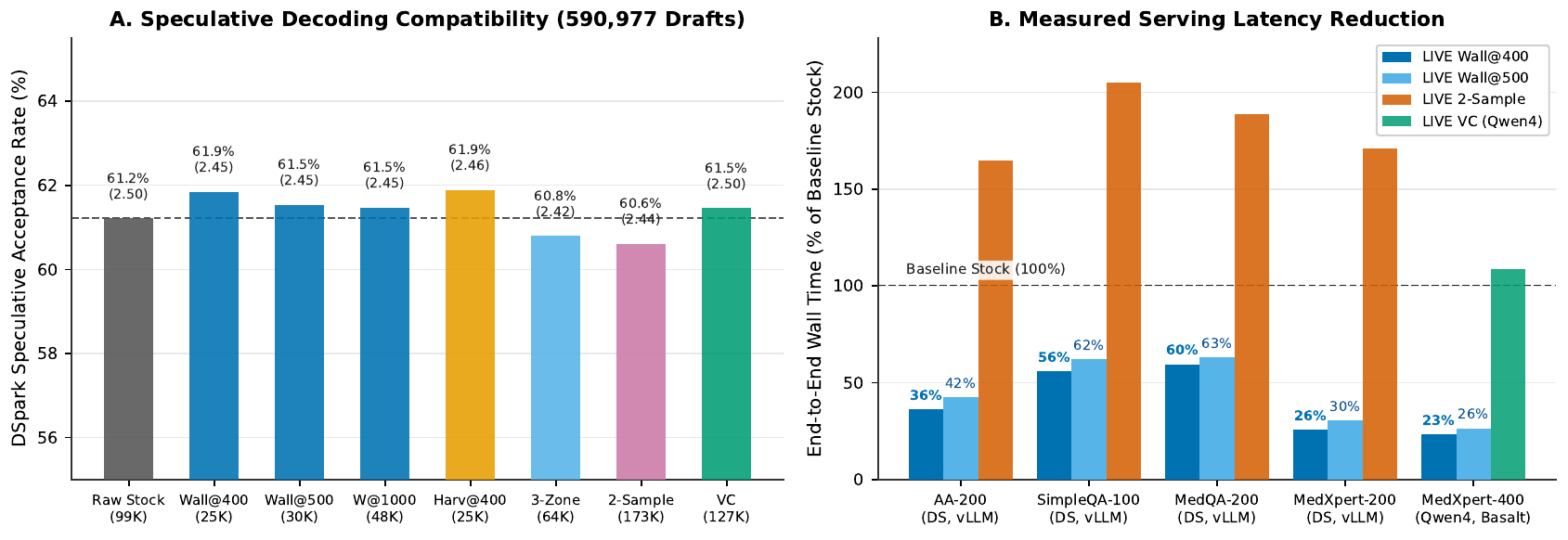}
  \caption{\textbf{Production serving telemetry.} (A) \texttt{DSpark} speculative decoding acceptance rate and mean accepted length (parentheses, tokens/step) across 590,977 live drafts on MedXpertQA-200, showing preserved speculative efficiency under all SSE proxy arms. (B) Directly measured end-to-end batch wall-clock duration relative to unrestricted baseline generation across all five benchmark-engine combinations.}
  \label{fig:systems}
\end{figure}

Figure~\ref{fig:systems} summarizes live serving telemetry. Across 590,977 live \texttt{DSpark} speculative drafts ($1{,}415{,}650$ draft tokens across 1,600 MedXpertQA DeepSeek prompts), speculative acceptance remained stable between raw vLLM serving (61.22\%, mean accepted length $2.503$ tokens/step, defined in vLLM as $1 + \text{accepted}/\text{drafts}$) and all \texttt{DeepSeek Shield} arms (61.47\%--61.85\% and $2.449$--$2.454$ tokens/step across \texttt{Wall@400/500/1000}; 61.89\% and $2.459$ for \texttt{Harvest@400}), confirming a clean compatibility check with zero sampler disruption. Across 19 of 20 isolated live DeepSeek arm runs spanning AA-200, SimpleQA-100, MedQA-200, and MedXpertQA-200, server-accounted \texttt{vllm:generation\_tokens\_total} deltas matched client-counted tokens at $1.0000\times$ ($0.9999\times$ on \texttt{Harvest@400}; $0.0$ mean overshoot across 413 SimpleQA/MedQA/MedXpertQA SSE aborts, $1.16$--$1.45$ tokens on AA-200). Because vLLM omits already-aborted in-flight work before updating generation counters, we report these figures conservatively as accounted generation-token reconciliation rather than direct GPU energy or FLOP measurements, paired with directly measured end-to-end batch wall-clock reductions of 37.8\% to 76.7\% across all five benchmark-engine stacks (Figure~\ref{fig:systems}B).

Finally, in exploratory non-factual controls configuring the same token-ID serving layer in \emph{harvest mode} (explicitly separating epistemic abstention from coding/agentic workflows), forced finalization at 8,192 tokens (+128-token boundary grace) on LiveCodeBench-Fresh-50~\citep{jain2025livecodebench} eliminated all 16,384-token truncations ($5 \to 0$) and reduced batch wall time by 30.3\%--32.6\% with no observed pass@1 regressions on DeepSeek Stock ($43/50 \to 45/50$, McNemar $p=0.50$) or \texttt{weightle.ss} ($40/50 \to 42/50$, $p=0.50$). On a 10-task agentic Crucible suite, 4,096-token turn caps maintained $8/10 \to 8/10$ completion while eliminating turn truncations ($1 \to 0$; timeouts $2 \to 2$) and cutting wall time by 16.0\%. On Basalt/Qwen4, where native \texttt{-{}-answer-room auto} already prevents truncations, an 8,192-token harvest cap scored numerically lower than Basalt's 12,288-token default ($30/50$ vs.\ $32/50$, McNemar $p=0.50$). Given these small sample sizes ($n=50$ and $n=10$), these controls are descriptive and do not establish formal non-inferiority.

\section{Discussion}
\label{sec:discussion}

This cross-architecture evaluation clarifies both the practical promise and the hard clinical boundaries of reasoning-length gating in medical and factual question answering.

\paragraph{Why single-wall abstention works where it works, and why forced answering fails.}
Across two unrelated model families and inference engines, prolonged deliberation reliably signals elevated error risk, outperforming post-hoc answer token logprobs on open-ended recall and specialist boards alike. Crucially, our matched 400-token comparison between \texttt{Wall@400} and \texttt{Harvest@400} demonstrates an actionable operational principle: when a reasoning model has not reached an answer within a short deliberation budget on a difficult clinical question, interrupting the trace and \emph{abstaining} yields substantially higher harm-weighted utility than forcing a final answer ($+14.75$ to $+17.0$ points at $\lambda=1$ and $+44.75$ to $+54.0$ points at $\lambda=2$, $p\le 0.002$ on both models). Equally striking, on Qwen4 MedXpertQA, letting the model think past 400 tokens consumed 80.1\% of baseline tokens for only $+0.50$ $U_1$ points ($p=0.887$) relative to \texttt{Harvest@400}; on DeepSeek 16K, extended thinking recovered $+9.50$ $U_1$ points over \texttt{Harvest@400} (from $-11.50$ to $-2.00$) yet still ended negative overall and far behind \texttt{Wall@500} ($+8.00$).

\paragraph{Harm-dependent clinical boundaries: no universal threshold or safety guarantee.}
Viewed through the Chow / Pauker--Kassirer useful $\lambda$-window (Equation~\eqref{eq:window}), our results expose a fundamental clinical limitation that is obscured when evaluating only against an ungated baseline. In clinical decision analysis, a plausible operating penalty ranges from $\lambda \approx 1$ ($p_t = 50\%$) for low-stakes literature lookup or supervised educational drafting to $\lambda \ge 2$--$4$ ($p_t = 67\%$--$80\%$) for specialist diagnostic or therapeutic recommendations where an erroneous answer carries at least twice the penalty of a correct answer's reward. No single harm ratio $\lambda$ makes token-budget gating universally beneficial across our medical benchmarks:
\begin{itemize}
  \item On high-accuracy medical vignettes (MedQA-USMLE, 96.5\% baseline), gating harms utility at ordinary harm ratios ($\lambda=1,2$) because baseline error odds ($0.036$) force $\lambda_{\mathrm{low}}=10.0$ (unconditional CI $[3.25, \infty)$).
  \item On hard specialist boards (MedXpertQA, 51--55\% baseline error among decisive answers), gating beats baseline and coverage-matched random abstention substantially, yet its useful window terminates at $\lambda_{\mathrm{high}} \approx 1.34$--$1.42$ on both models. Whenever erroneous specialist recommendations carry at least twice the penalty of a correct answer's reward ($\lambda \ge 2$), universal abstention outperforms even the best standalone reasoning wall ($0.0$ vs.\ $-11.0$, statistically significant on Qwen4 and numerically adverse on DeepSeek).
\end{itemize}
Thus, token-budget gating is an inexpensive triage and compute-control layer, \emph{not} a standalone clinical safety certificate. Where high-stakes deployment demands $\lambda \ge 2$ on difficult queries, gating must be paired with richer verification, retrieval augmentation, verbalized confidence screening, or mandatory human escalation.

\paragraph{Local threshold calibration rule for deployment teams.}
Because optimal wall placement depends on model verbosity, baseline error odds, and institutional harm tolerance $\lambda$, fixed universal thresholds should not be deployed blindly. A local clinical AI team should calibrate $T$ on a representative development split and verify it on a separate held-out validation split ($N \ge 200$--$400$ items with ground-truth labels to avoid wide or degenerate bootstrap intervals) in three steps: (1) run unrestricted baseline inference once, logging per-item reasoning tokens $r_i$ and correctness $y_i$; (2) for candidate walls $T \in \{250, 300, \dots, 2000\}$, compute empirical $U_\lambda(T) = \frac{100}{N}(A_{\mathrm{kept}}(T) - \lambda B_{\mathrm{kept}}(T))$ alongside bootstrap 95\% confidence intervals for $\lambda_{\mathrm{low}}(T) = A_{\mathrm{rem}}(T)/B_{\mathrm{rem}}(T)$ (treating $B_{\mathrm{rem}}=0$ as $+\infty$) and $\lambda_{\mathrm{high}}(T) = A_{\mathrm{kept}}(T)/B_{\mathrm{kept}}(T)$ on the held-out split; and (3) deploy \texttt{Wall@}$T^*$ only if the institution's target $\lambda$ lies strictly inside the validated bootstrap interval $(\lambda_{\mathrm{low}}^{\mathrm{upper}}, \lambda_{\mathrm{high}}^{\mathrm{lower}})$ (otherwise leave generation ungated when $\lambda$ lies below $\lambda_{\mathrm{low}}$ or enforce mandatory human referral when $\lambda$ exceeds $\lambda_{\mathrm{high}}$).

\paragraph{Limitations.}
Several methodological limitations constrain our conclusions. First, all medical evaluations used static multiple-choice examination benchmarks rather than prospective electronic health record workflows, clinician-graded patient outcomes, or clinically elicited harm ratios; accordingly, benchmark incorrect answers are not equivalent to demonstrated patient harms, and potential benchmark contamination in open weights cannot be ruled out. Second, our evaluation spans two open-weight model families, and benchmark difficulty is confounded with response format (free-form recall vs.\ 4- and 10-option MCQ), so the factual-to-specialist AUROC attenuation should be interpreted as a consistent descriptive pattern across the tested systems rather than a universal scaling law. Third, the MedQA-200 cohort contained only 7 baseline errors ($B_{\mathrm{rem}}=2$ at \texttt{Wall@400}, causing 13.7\% zero-denominator bootstrap resamples), precluding statistical ranking among competing abstention policies in that regime. Fourth, our prespecified Qwen4 protocol was frozen locally prior to execution rather than deposited in a third-party timestamped registry; we therefore report it strictly as prespecified rather than preregistered. Fifth, combined \texttt{Wall + VC} results were simulated retrospectively on \texttt{VC} traces and require prospective live validation. Finally, we evaluated multiple walls, comparators, and $\lambda$ levels; the prespecified primary utility contrast (H2, $p<0.001$) and coverage-matched random-abstention tests on Qwen4 ($p<0.001$) survive conservative Bonferroni adjustment across the six primary confirmatory tests ($\alpha = 0.05/6 = 0.0083$), whereas H1 was null ($p=0.681$) and secondary subgroup or post-hoc threshold sweeps should be treated as exploratory.

\section{Conclusion}
\label{sec:conclusion}

Monitoring reasoning token counts mid-stream provides a zero-patch (vLLM) or lightweight native-hook (Basalt), speculative-decoding-compatible abstention control that substantially reduces inference latency (38\%--77\%) and outperforms both forced answering at matched token budgets and coverage-matched random abstention across two open-weight architectures. At the same time, framing selective abstention through the Chow / Pauker--Kassirer useful $\lambda$-window reveals sharp operating limits: gating hurts utility on saturated exams at ordinary harm ratios and trails universal abstention on hard specialist boards whenever wrong answers carry twice the penalty of a correct answer's reward. Responsible clinical deployment therefore requires treating reasoning-length gating as a calibrated, task-dependent triage and compute-efficiency layer rather than a general guarantee of medical reliability.

\section*{Data and Code Availability}
All open-source controllers, native Basalt patches, benchmark runners, prespecified item manifests, prompts, local calibration utilities, and per-item JSON evaluation logs are publicly archived under the Apache License 2.0 at \url{https://github.com/QuattroSparks/deepseek-shield} and \url{https://github.com/QuattroSparks/basalt-shield}. Upstream serving engines and model weights retain their respective licenses: \texttt{spark-ds41f} (\url{https://github.com/christopherowen/spark-ds41f}), Basalt (\url{https://github.com/jesdga95/basalt}), Qwen4 DGX Spark recipe (\url{https://github.com/QuattroSparks/Qwen4-35B-A3B-DGX-Spark}), and \texttt{weightle.ss} (\url{https://huggingface.co/msuiche/DeepSeek-V4.1-Flash-1214-msuiche-cyber-GLP-L40}).

\section*{Declarations}
\paragraph{Funding.} This research received no specific grant from funding agencies in the public, commercial, or not-for-profit sectors; all local inference was performed on on-premises hardware.
\paragraph{Declaration of Competing Interest.} The authors declare that they have no known competing financial interests or personal relationships that could have appeared to influence the work reported in this paper.
\paragraph{CRediT Authorship Contribution Statement.} \textbf{Vincenzo Venerito:} Conceptualization, Methodology, Software, Investigation, Formal analysis, Data curation, Visualization, Writing (original draft). \textbf{Giuseppe Lopalco:} Clinical validation, Writing (review and editing). \textbf{Sergio Del Vescovo:} Clinical validation, Writing (review and editing). \textbf{Sabina Tangaro:} Methodology, Formal analysis review, Writing (review and editing). \textbf{Florenzo Iannone:} Supervision, Clinical validation, Writing (review and editing).
\paragraph{Declaration of Generative AI Use in Writing.} During the preparation of this work, the authors used large language model coding assistants for software prototyping, LaTeX formatting, and adversarial manuscript auditing. All experimental code, statistical outputs, tables, figures, and clinical interpretations were independently verified by the authors, who take full responsibility for the content of the publication.

\section*{Acknowledgments}
The authors thank Christopher Owen (\texttt{spark-ds41f}), Matt Suiche (\texttt{weightle.ss}), and Jes{\'u}s Gulfo (\texttt{jesdga95}, Basalt) for maintaining the open-source serving stacks and checkpoints that enabled reproducible on-premises benchmarking.

\bibliographystyle{plainnat}
\bibliography{references}

@article{venerito2025lancet,
  title   = {Reasoning large language models in rheumatology: a call for responsible action},
  author  = {Venerito, Vincenzo and Iannone, Florenzo and Gupta, Latika},
  journal = {The Lancet Rheumatology},
  volume  = {7},
  number  = {6},
  pages   = {e384--e386},
  year    = {2025},
  doi     = {10.1016/S2665-9913(25)00101-8}
}

@article{chow1970optimum,
  title   = {On optimum recognition error and reject tradeoff},
  author  = {Chow, C. K.},
  journal = {IEEE Transactions on Information Theory},
  volume  = {16},
  number  = {1},
  pages   = {41--46},
  year    = {1970},
  doi     = {10.1109/TIT.1970.1054406}
}

@article{pauker1980threshold,
  title   = {The threshold approach to clinical decision making},
  author  = {Pauker, Stephen G. and Kassirer, Jerome P.},
  journal = {New England Journal of Medicine},
  volume  = {302},
  number  = {20},
  pages   = {1109--1117},
  year    = {1980},
  doi     = {10.1056/NEJM198005153022003}
}

@article{vickers2006decision,
  title   = {Decision curve analysis: a novel method for evaluating prediction models},
  author  = {Vickers, Andrew J. and Elkin, Elena B.},
  journal = {Medical Decision Making},
  volume  = {26},
  number  = {6},
  pages   = {565--574},
  year    = {2006},
  doi     = {10.1177/0272989X06295361}
}

@article{jin2021medqa,
  title   = {What disease does this patient have? A large-scale open domain question answering dataset from medical exams},
  author  = {Jin, Di and Pan, Eileen and Oufattole, Nassim and Weng, Wei-Hung and Fang, Hanyi and Szolovits, Peter},
  journal = {Applied Sciences},
  volume  = {11},
  number  = {14},
  pages   = {6421},
  year    = {2021},
  doi     = {10.3390/app11146421}
}

@article{zuo2025medxpertqa,
  title   = {{MedXpertQA}: Benchmarking Expert-Level Medical Reasoning and Understanding},
  author  = {Zuo, Yuxin and Qu, Shang and Li, Yifei and Chen, Zhangren and Zhu, Xuekai and Hua, Ermo and Zhang, Kaiyan and Ding, Ning and Zhou, Bowen},
  journal = {arXiv preprint arXiv:2501.18362},
  year    = {2025}
}

@article{devic2025tracelength,
  title   = {Trace Length is a Simple Uncertainty Signal in Reasoning Models},
  author  = {Devic, Siddartha and Peale, Charlotte and Bradley, Arwen and Williamson, Sinead and Nakkiran, Preetum and Gollakota, Aravind},
  journal = {arXiv preprint arXiv:2510.10409},
  year    = {2025}
}

@article{muennighoff2025s1,
  title   = {s1: Simple test-time scaling},
  author  = {Muennighoff, Niklas and Yang, Zitong and Shi, Weijia and Li, Xiang Lisa and Fei-Fei, Li and Hajishirzi, Hannaneh and Zettlemoyer, Luke and Liang, Percy and Cand{\`e}s, Emmanuel and Hashimoto, Tatsunori},
  journal = {arXiv preprint arXiv:2501.19393},
  year    = {2025}
}

@inproceedings{wang2023selfconsistency,
  title     = {Self-Consistency Improves Chain of Thought Reasoning in Language Models},
  author    = {Wang, Xuezhi and Wei, Jason and Schuurmans, Dale and Le, Quoc V. and Chi, Ed H. and Narang, Sharan and Chowdhery, Aakanksha and Zhou, Denny},
  booktitle = {International Conference on Learning Representations (ICLR)},
  year      = {2023},
  note      = {arXiv:2203.11171}
}

@article{farquhar2024semantic,
  title   = {Detecting hallucinations in large language models using semantic entropy},
  author  = {Farquhar, Sebastian and Kossen, Jannik and Kuhn, Lorenz and Gal, Yarin},
  journal = {Nature},
  volume  = {630},
  number  = {8017},
  pages   = {625--630},
  year    = {2024},
  doi     = {10.1038/s41586-024-07421-0}
}

@article{deepseek2025r1,
  title   = {{DeepSeek-R1}: Incentivizing Reasoning Capability in {LLMs} via Reinforcement Learning},
  author  = {{DeepSeek-AI}},
  journal = {arXiv preprint arXiv:2501.12948},
  year    = {2025}
}

@article{jackson2025omniscience,
  title   = {{AA-Omniscience}: Evaluating Cross-Domain Knowledge Reliability in Large Language Models},
  author  = {Jackson, Declan and Keating, William and Cameron, George and Hill-Smith, Micah},
  journal = {arXiv preprint arXiv:2511.13029},
  year    = {2025}
}

@article{wei2024simpleqa,
  title   = {Measuring short-form factuality in large language models},
  author  = {Wei, Jason and Nguyen, Karina and Chung, Hyung Won and Jiao, Yunxin Joy and Papay, Spencer and Glaese, Amelia and Schulman, John and Fedus, William},
  journal = {arXiv preprint arXiv:2411.04368},
  year    = {2024}
}

@inproceedings{jain2025livecodebench,
  title     = {{LiveCodeBench}: Holistic and Contamination Free Evaluation of Large Language Models for Code},
  author    = {Jain, Naman and Han, King and Gu, Alex and Li, Wen-Ding and Yan, Fanjia and Zhang, Tianjun and Wang, Sida I. and Solar-Lezama, Armando and Sen, Koushik and Stoica, Ion},
  booktitle = {International Conference on Learning Representations (ICLR)},
  year      = {2025},
  note      = {arXiv:2403.07974}
}

@inproceedings{kwon2023vllm,
  title     = {Efficient Memory Management for Large Language Model Serving with {PagedAttention}},
  author    = {Kwon, Woosuk and Li, Zhuohan and Zhuang, Siyuan and Sheng, Ying and Zheng, Lianmin and Yu, Cody Hao and Gonzalez, Joseph E. and Zhang, Hao and Stoica, Ion},
  booktitle = {Proceedings of the 29th Symposium on Operating Systems Principles (SOSP)},
  pages     = {611--626},
  year      = {2023}
}

@inproceedings{leviathan2023speculative,
  title     = {Fast Inference from Transformers via Speculative Decoding},
  author    = {Leviathan, Yaniv and Kalman, Matan and Matias, Yossi},
  booktitle = {International Conference on Machine Learning (ICML)},
  pages     = {19274--19286},
  year      = {2023}
}

@inproceedings{tian2023calibration,
  title     = {Just Ask for Calibration: Strategies for Eliciting Calibrated Confidence Scores from Language Models Fine-Tuned with Human Feedback},
  author    = {Tian, Katherine and Mitchell, Eric and Zhou, Allan and Sharma, Archit and Rafailov, Rafael and Yao, Huaxiu and Finn, Chelsea and Manning, Christopher D.},
  booktitle = {Proceedings of the 2023 Conference on Empirical Methods in Natural Language Processing (EMNLP)},
  pages     = {5433--5442},
  year      = {2023}
}

@article{kadavath2022know,
  title   = {Language Models (Mostly) Know What They Know},
  author  = {Kadavath, Saurav and Conerly, Tom and Askell, Amanda and Henighan, Tom and Drain, Dawn and Perez, Ethan and Schiefer, Nicholas and Hatfield-Dodds, Zac and DasSarma, Nova and Tran-Johnson, Eli and Johnston, Scott and El-Showk, Sheer and Jones, Andy and Elhage, Nelson and Hume, Tristan and Chen, Anna and Bai, Yuntao and Bowman, Sam and Fort, Stanislav and Ganguli, Deep and Hernandez, Danny and Jacobson, Josh and Kernion, Jackson and Kravec, Shauna and Lovitt, Liane and Ndousse, Kamal and Olsson, Catherine and Ringer, Sam and Amodei, Dario and Brown, Tom and Clark, Jack and Joseph, Nicholas and Mann, Ben and McCandlish, Sam and Olah, Chris and Kaplan, Jared},
  journal = {arXiv preprint arXiv:2207.05221},
  year    = {2022}
}

@inproceedings{geifman2017selective,
  title     = {Selective Classification for Deep Neural Networks},
  author    = {Geifman, Yonatan and El-Yaniv, Ran},
  booktitle = {Advances in Neural Information Processing Systems (NeurIPS)},
  volume    = {30},
  year      = {2017}
}

\end{document}